%% file: main.tex
\documentclass[10pt,twocolumn]{article}
\usepackage[T1]{fontenc}
\usepackage[utf8]{inputenc}
\usepackage{mathpazo}
\usepackage[a4paper,left=0.7in,right=0.7in,top=0.9in,bottom=1in,columnsep=0.3in]{geometry}
\usepackage{titlesec}
\titleformat{\section}{\large\bfseries}{\thesection.}{.5em}{}
\titleformat{\subsection}{\normalsize\bfseries}{\thesubsection.}{.5em}{}
\titlespacing*{\section}{0pt}{10pt plus 2pt minus 2pt}{5pt plus 1pt minus 1pt}
\titlespacing*{\subsection}{0pt}{8pt plus 2pt minus 2pt}{4pt plus 1pt minus 1pt}
\usepackage{microtype}
\usepackage{amsmath,amssymb}
\usepackage{graphicx}
\usepackage[font=small,labelfont=bf,labelsep=period]{caption}
\usepackage{booktabs}
\usepackage{xcolor}
\usepackage[hidelinks]{hyperref}
\usepackage{orcidlink}

\graphicspath{{figures/}}


\title{Visualizing the Evolution of High-Dimensional Data with Temporal UMAP}
\author{\large Maximilian Noichl\,\orcidlink{0000-0003-4518-0837}\\[3pt]
  \normalsize Department of Philosophy and Religious Studies, Utrecht University\\[2pt]
  \normalsize\href{mailto:m.a.noichl@uu.nl}{\texttt{m.a.noichl@uu.nl}}}
\date{}

\newcommand{\blockdots}[1]{\noalign{\vskip-.4\normalbaselineskip}\multicolumn{#1}{@{}l@{}}{\color{black!70}\leaders\hbox to 2.6pt{\hss\rule[.5ex]{.8pt}{.8pt}\hss}\hfill\kern0pt}\\\noalign{\vskip-.4\normalbaselineskip}}

\input{tables/timing_numbers.tex}

\usepackage{fancyhdr}
\makeatletter
\renewcommand{\@maketitle}{%
  \newpage\null
  \noindent\rule{\textwidth}{0.8pt}
  \begin{center}{\huge\scshape \@title\par}\end{center}
  \noindent\rule{\textwidth}{0.8pt}\vskip 1em
  \begin{center}{\large\begin{tabular}[t]{c}\@author\end{tabular}\par}\end{center}
  \vskip 1.2em}
\renewenvironment{abstract}{\begin{center}\textbf{Abstract}\end{center}\begin{list}{}{\leftmargin=1in\rightmargin=1in}\item\relax\small}{\end{list}}
\makeatother

\begin{document}
\makeatletter
\twocolumn[
\begin{@twocolumnfalse}
\maketitle

\begin{abstract}
\input{sections/abstract}
\end{abstract}

\vspace{2em}
\end{@twocolumnfalse}
]
\makeatother
\thispagestyle{plain}
\footnotetext[1]{The proposed implementation of Temporal UMAP is available at \url{https://github.com/MNoichl/temporal_umap}, and the full code to reproduce the analysis reported in this paper is available at \url{https://github.com/MNoichl/temporal_umap_paper}.}

\input{sections/introduction}
\input{sections/related_work}
\input{sections/method}
\input{sections/experimental_setup}
\input{sections/results}
\input{sections/discussion}
\input{sections/conclusion}

\section*{AI Usage Statement}
\input{sections/ai_usage}

{\small
\makeatletter\let\latex@thebibliography\thebibliography
\renewcommand{\thebibliography}[1]{\latex@thebibliography{#1}\setlength{\itemsep}{1pt plus 1pt}\setlength{\parsep}{0pt}}\makeatother
\bibliographystyle{plain}
\bibliography{references}
}

\raggedbottom
\onecolumn

\appendix
\input{sections/appendix}

\end{document}

%% file: tables/timing_numbers.tex
\newcommand{\RuntimeCostMedian}{11}

%% file: sections/abstract.tex
Nonlinear dimensionality reduction is a crucial tool for exploring complex, high-dimensional datasets across the sciences.
Such data often represent an evolution over time, in which groups shift, split, diverge, or recombine.
Yet few methods display such data in a way that is faithful both to the structure of the dataset and to its temporal organization, such that the evolution of its structure becomes apparent at a glance.
We introduce Temporal UMAP\footnotemark{}, a small and cheap modification of the UMAP dimensionality reduction algorithm that adds a loss for temporal reconstruction, allowing high-dimensional data to be visualized in two dimensions such that one dimension serves as an interpretable time axis.
We demonstrate the method on a wide range of datasets drawn from culture, the scientific literature, single-cell genomics, and interpretability research, as well as on simulated data, show that it recovers structure better than existing solutions to this problem, and give indications for best practices.

%% file: sections/introduction.tex
\section{Introduction}

\begin{figure*}[t]
  \centering
  \includegraphics[width=\textwidth]{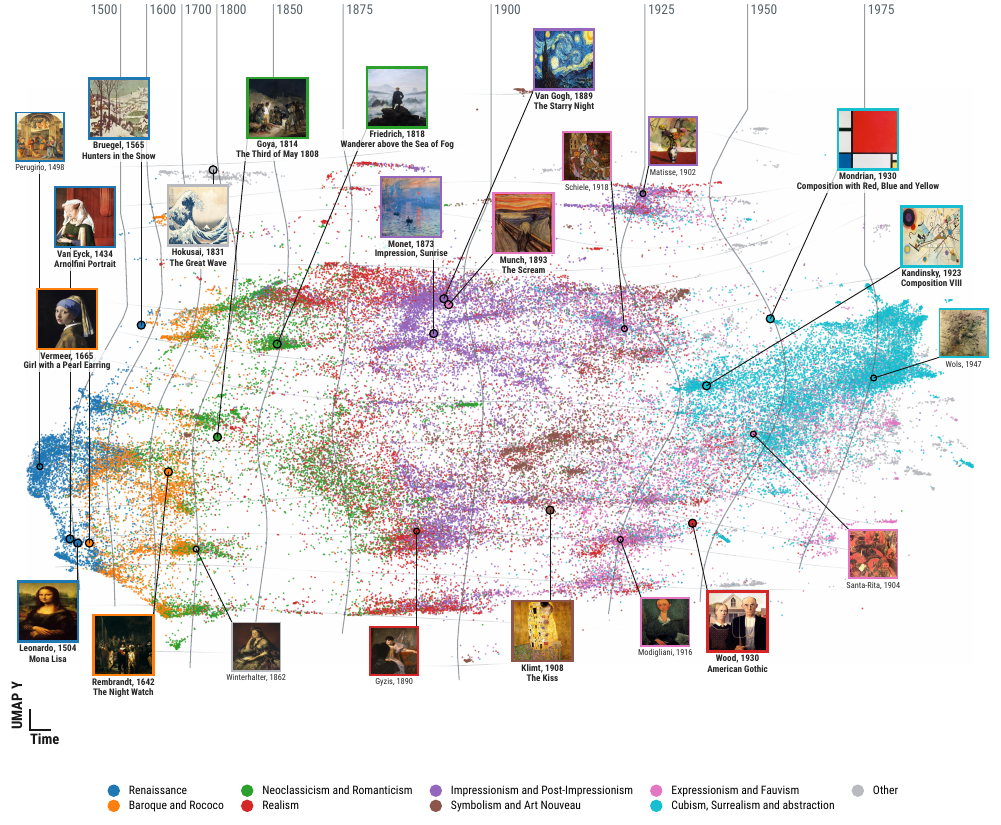}
  \caption{Visualization of the WikiArt dataset showing the evolution of largely Western painting from the 1400s to the 2000s. One can clearly see strands of styles and motifs and the evolution and alternation of styles over time. A comparison with other methods is shown in Figure~\ref{fig:comparison-wikiart} of the appendix.}
  \label{fig:wikiart-showcase}
\end{figure*}

Two-dimensional maps of high-dimensional data, such as those produced by t-SNE~\cite{vandermaaten2008tsne} and UMAP~\cite{umap_arxiv} (see~\cite{debodt2025lowdimensional} for a review), are a common way to explore large datasets in many fields, including the computational humanities~\cite{wevers2020visual,noichl2021modeling,noichl2023templates,luhmann2022dh,boehm2022theoretical}, computational social science~\cite{waller2021social,gonzalezmarquez2024landscape}, computer science~\cite{rauber2017hidden}, single-cell genomics~\cite{becht2019umap,kobak2019art}, human genomics~\cite{diazpapkovich2019umap}, chemistry~\cite{probst2020tmap}, and physics~\cite{traven2017galah,anders2018tsne}.
Much of this data is imbued with some notion of time: artistic styles change through history, cells pass through developmental stages, and artificial neural networks change as they undergo training.
Often, the questions scientists ask of such data concern the temporal evolution of its structure far more than its static composition at one point in time.

A simple and common way of approaching this problem is to add a further axis of variation to the map, either by coloring the points according to their time, or by computing a two-dimensional map and displaying it in three dimensions, with the additional axis indicating time~\cite{dadu2023aligned}.
But both approaches are unsatisfactory: coloring (see Figure~\ref{fig:comparison-time} in the appendix for examples) and three-dimensional plotting~\cite{coimbra2016explaining} alike hide much important structure through overplotting, especially when confined to non-interactive media such as journal articles.
Coloring by time moreover uses up the color channel, so that classes or clusters can no longer be shown in the same picture.

We thus formulate the following demands for a technique of time-sensitive dimensionality reduction for visualization: (1) both the global and the local structure of the original dataset ought to be recovered with a faithfulness that is not markedly lower than that of the original technique, and (2) the temporal ordering of the dataset ought to be readily apparent.

We solve this problem by introducing an additional temporal loss into the layout optimization of the UMAP algorithm.
UMAP works by first efficiently building a nearest-neighbor graph of the high-dimensional data and then laying out a reweighted version of that graph in the low-dimensional target space.
We change this layout process in two ways.
We initialize it with the time rank of each point on one axis and a one-dimensional spectral layout on the other, and we add to its loss a force that pulls each point along the time axis toward its appropriate time range.
This pull is soft and competes with the pull of the similarity structure of the dataset.
We therefore introduce a new parameter, the temporal weight $\lambda$, which regulates the strength of the pull: $\lambda = 0$ leaves UMAP's own optimization untouched, so that the result differs from an ordinary UMAP embedding only through the starting layout, while large values of $\lambda$ hold each data point ever more strictly to its time slot.
For the purposes of this paper, we set $\lambda = 0.2$ unless stated otherwise, which achieves a good trade-off between recovering the structure of the dataset and its temporal ordering.
Apart from these modifications, the UMAP algorithm remains fully unchanged: all its usual options, such as the metric, the minimum distance, and the number of nearest neighbors in the neighbor graph, remain available, and only a minor cost, a median of \RuntimeCostMedian\% in our experiments, is added to its runtime.

We investigate the proposed algorithm on a wide range of datasets from a variety of disciplines and find that it meets both of our demands, (1) and (2), albeit by introducing a trade-off between them, making it a good option for the visualization of time-varying high-dimensional data.

%% file: sections/related_work.tex
\begin{figure*}[t]
  \centering
  \includegraphics[width=\textwidth]{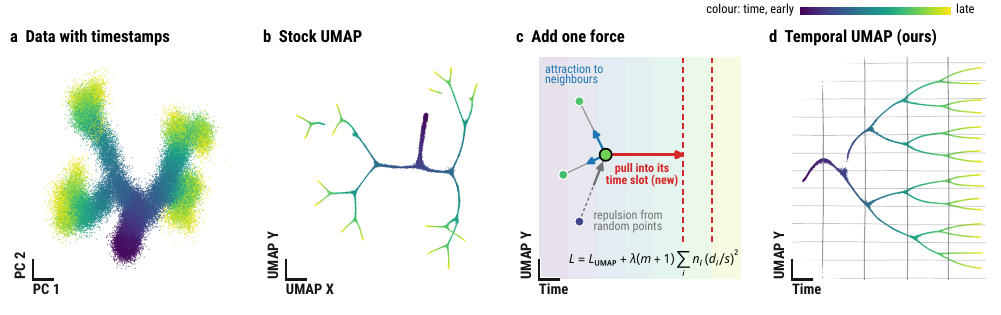}
  \caption{A schematic description of the proposed workflow on a simulated dataset of branching random walks (a, first two principal components shown) inspired by~\cite{moon2019phate}. The dataset is a Gaussian random walk in 60 dimensions that runs over one shared time interval; every branch splits into two independent walks, four times over and at times that differ slightly from branch to branch, giving sixteen final branches. Each observation is the position of a randomly chosen branch at a random time, plus independent Gaussian noise on every feature; 80,000 observations are shown. Stock UMAP lays out the dataset without regard to time (b); we add a loss term that pulls data points toward their rank time slot (c), resulting in a layout in which one of the axes can be read as time (d).}
  \label{fig:method}
\end{figure*}

\section{Related Work}

A first, naive way of solving this problem is to embed the data into a single dimension with a technique such as UMAP and to plot that dimension against the time axis.
But, as we will show, this approach struggles to recover both the local and the global structure of the dataset.
Temporal multidimensional scaling~\cite{jackle2016temporal} follows a similar principle: it slides a window with overlap along time-ordered data and computes a one-dimensional MDS separately for each window.
Most other methods that approach this problem are focused on settings in which data points reoccur across time.
Aligned UMAP~\cite{umap_repo,aligned_umap_docs} (see~\cite{dadu2023aligned} for an application), for example, has to divide the time axis into chunks, between which data points have to be related over time.
One way of achieving this for individual data points is by allowing the chunks to overlap.
Poli\v{c}ar and Zupan~\cite{policar2025temporal} extend t-SNE with two temporal loss terms to improve how well data points temporally align.
While this can aid in disentangling temporal structure in embeddings, it does not provide the layouts with an easily readable time axis and depends on sequences of linked observations.
EvolvED~\cite{prasad2026evolved} shows how the outputs of diffusion models evolve during the generation process by adding a loss to t-SNE that pulls data points toward their time steps along a radial or rectilinear axis, and an alignment loss to keep them consistent over time steps.
Finally, a recently proposed technique is IRIS~\cite{iris2026}, which gives each point a radius determined by its time and arranges the points by similarity around the circle, and thus projects the dataset onto a circular display.
This has the advantage of exact time ordering, and for some datasets a circular arrangement might be more appropriate than a linear one, while for many others the reverse is true.
We view IRIS as a reasonable alternative to our proposed method in some use cases.
We note, though, that the circular presentation is spatially much less efficient for many datasets, and that its overall performance on the recovery of both nearest neighbors and global structure is worse than that of our proposed method.

%% file: sections/method.tex
\section{Method}
\label{sec:method}

Figure~\ref{fig:method} gives an overview of the method.
Exactly like UMAP, the method assumes a number of observations
$X_i \in \mathbb{R}^D$, $i = 1, \dots, N$, and a hyperparameter $k$ that for
each $X_i$ yields the set $X_{i_1}, \dots, X_{i_k}$ of its $k$ nearest
neighbors under a metric $d$. It further needs one time stamp $t_i$
associated with each observation. The method yields one map position
$z_i = (x_i, y_i)$ for each observation. In the following, we assume $x$ to be the
time axis.
The time stamps must be at least
ordinal and can be the same for several observations. They are converted to
ranks because, in our experience, most data with a time component exhibit a
pronounced imbalance in sampling density. It is therefore beneficial to
spread out densely sampled periods and compress sparsely sampled ones. Each
unique time stamp occupies a time slot, an interval on the $x$ axis, shared
by all observations of the same rank. The time slots are set
using the midrank $r_i \in (0, 1)$ of $t_i$ among all time stamps, which is then placed on the horizontal axis according to
$c(r) = s\,(r - \bar{r}) / \sigma_r$, where $\bar{r}$ and $\sigma_r$ are the
mean and standard deviation of the ranks, with $s = 5$. This sets the time
axis to a scale similar to that of the $y$ axis, which is scaled to the
range $[0, 10]$ in the spectral initialization.

Our main change to
regular UMAP is the addition of a loss term that pulls data points toward
their time slots, while graph construction and layout optimization follow
UMAP~\cite{umap_arxiv}\footnote{In version 0.6.0 of its reference
implementation~\cite{umap_repo}, with its new layout pipeline
(\texttt{compatibility\_layout=False}). This holds for datasets of more
than 1,024 and at most 200,000 observations. Outside this range, the library uses slightly different sampling routines.\looseness=-1} exactly.
Let $d_i$ denote the horizontal distance from $x_i$ to its time slot, with
$d_i = 0$ if $x_i$ lies within its slot. Schematically, our loss is
\begin{equation}
  L = L_{\mathrm{UMAP}} + \lambda (m + 1) \sum_{i=1}^{N} n_i \left( \frac{d_i}{s} \right)^{2}.
  \label{eq:loss}
\end{equation}
Here, $\lambda$ denotes the weighting factor of the new loss, which we set as
a hyperparameter. At $\lambda = 0$, we reproduce the original UMAP layout
process from the same starting layout.
The constant $m$ is UMAP's negative sample rate, which defaults to 5, and
$n_i$ is the expected number of edges that UMAP samples for observation $i$
in one epoch. The latter adapts the temporal loss so that weakly connected
observations are not affected by the temporal pull more than highly
connected ones.
This loss means that each point is pulled horizontally toward its time slot
with a strength of $2 \lambda (m + 1)\, n_i\, d_i / s^2$. Thus, points can arrange
themselves freely according to their high-dimensional structure once they
lie within their time slots. As they move away from their slots, they are
pulled back toward them with a force proportional to their distance from
their respective slots.

UMAP's optimizer samples edges in proportion to their weight, and in each
epoch sums the resulting gradients of a point and takes one Adam
step~\cite{kingma2015adam}. Before the step, we simply add this pull to the
$x$ part of this sum.
The step size schedule is the library's schedule for a good starting layout.
The UMAP baseline of our
comparisons uses the library's defaults, which still run its classic
pipeline.
All our experiments use $\lambda = 0.2$ and
500 epochs of optimization unless stated otherwise.

Unless stated otherwise, we construct UMAP's fuzzy graph
based on the features using $k = 20$ nearest neighbors.
To initialize the layout, we set $y_i$ to the leading component of the
spectral embedding of the graph, scaled to the range $[0, 10]$ as in UMAP's
classic spectral initialization, and $x_i$ to the time position $c(r_i)$ of
each observation. We show the influence of other possible initializations in
Figure~\ref{fig:start-final-maps} in the appendix
and the initializations themselves in
Figure~\ref{fig:start-layouts}.

To underscore the nonlinear nature of the time axis in the finished
embeddings, we implement adaptive grid lines that indicate local time along
the clusters.

%% file: sections/experimental_setup.tex
\section{Experimental Setup}
\label{sec:experimental-setup}

\begin{figure*}[t]
  \centering
  \includegraphics[width=\textwidth,height=.7\textheight,keepaspectratio]{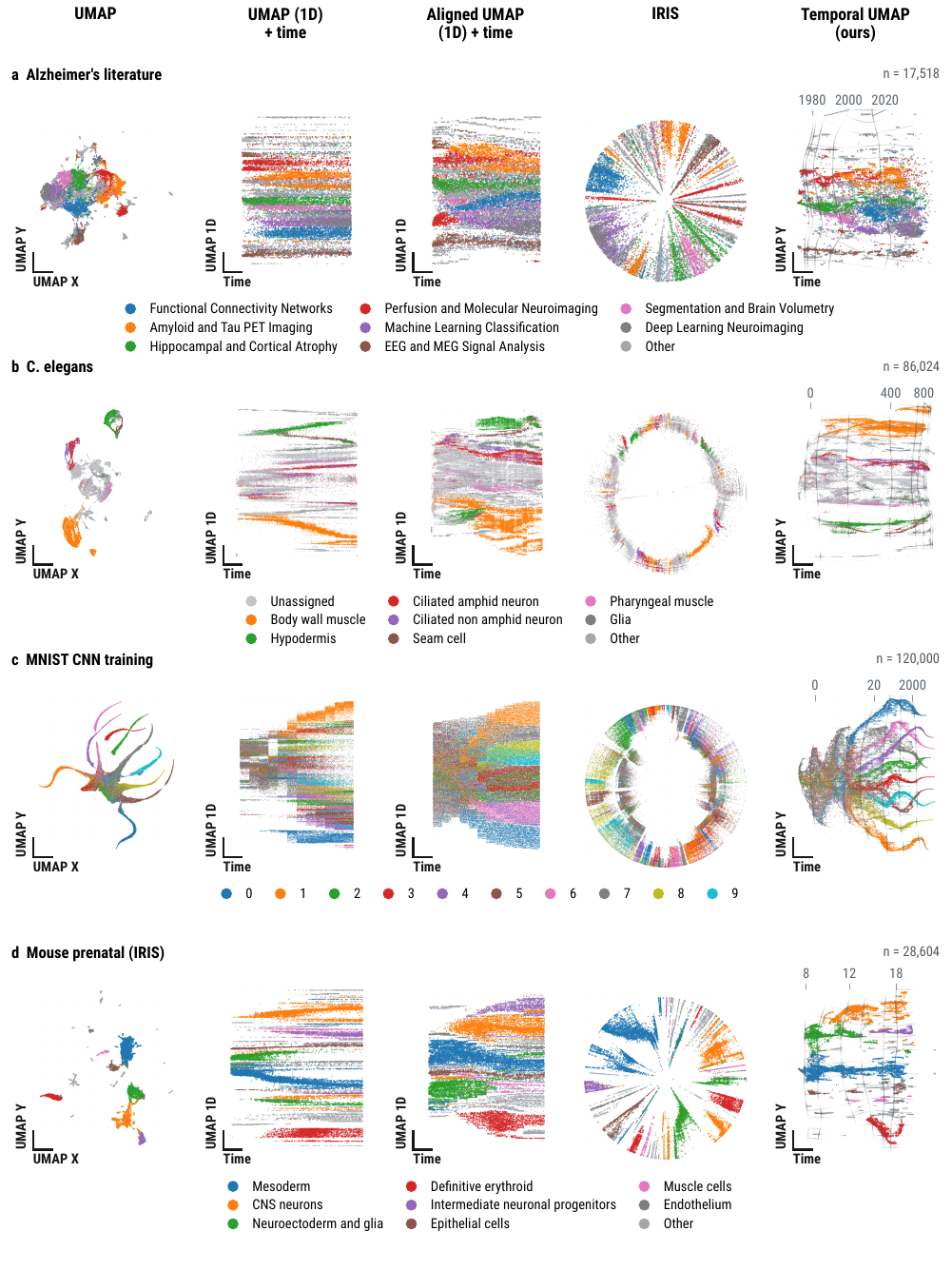}
  \caption{Comparison of plain UMAP with several approaches to dimensionality reduction with a temporal component. Methods are shown in the columns and datasets in the rows; colors are taken from the respective annotations of the source datasets. We note how our proposed method recovers the cluster similarity structures of the original UMAP well while showing the dataset's temporal evolution. In the 1D UMAP + time and 1D Aligned UMAP + time panels, observations that share a time stamp are spread at random over their time stamp's share of the time axis, for display only.}
  \label{fig:method-comparison}
\end{figure*}

\subsection{Datasets}

To demonstrate and investigate the properties of this alteration to the UMAP
algorithm, we test it on a diverse set of datasets from different domains.

\emph{Alzheimer's literature.}
17,518 articles on neuroimaging in Alzheimer's disease and related dementias,
published between 1975 and 2025, each represented by a text embedding of its
title and abstract. Time is the publication date. This dataset is one of those
used in the evaluation of IRIS~\cite{iris2026}.

\emph{C. elegans embryogenesis.}
Single-cell gene expression of 86,024 cells from developing \emph{C. elegans}
embryos~\cite{packer2019}, reduced to 50 principal components. Time is the
estimated age of the embryo a cell was taken from.

\emph{MNIST classifier training.}
Following~\cite{quinn2019inpca}, we train a small convolutional network on
MNIST and record the class probabilities it predicts for the 10,000 test
images at 12 checkpoints, which gives 120,000 ten-dimensional observations.
Time is the training step of the checkpoint.

\emph{Mouse prenatal development.}
Single-nucleus gene expression profiles of 28,604 nuclei from mouse
embryos~\cite{qiu2024mouse}, in the subset released by the authors of
IRIS~\cite{iris_mouse_data} and reduced to 300 principal components. Time is
the developmental stage of the embryo, one of 43 between day 8 and birth. This
dataset is also used in the evaluation of IRIS~\cite{iris2026}.

\emph{arXiv} (comparison shown in the appendix, Figure~\ref{fig:comparison-arxiv}).
281,816 arXiv papers from 1993 to 2024, each represented by a published text
embedding of its title and abstract~\cite{arxiv_ml_dataset}. Time is the date
on which the paper was created.

\emph{WikiArt} (comparison shown in the appendix, Figure~\ref{fig:comparison-wikiart}).
76,536 paintings dated 1400 or later from the WikiArt
collection~\cite{wikiart_dataset}, each represented by image features
of SigLIP~2~\cite{tschannen2025siglip2} reduced to 100 principal components. Time
is the year of the painting.

\emph{Go openings} (comparison shown in the appendix, Figure~\ref{fig:comparison-go}).
The first 50 moves of 118,193 professional Go games played between 1600 and
2024~\cite{beheim2025go}, each represented by its edit distances to 256
landmark games. Time is the year in which the game was played.

\begin{table*}[t]
  \centering\small\setlength{\tabcolsep}{4pt}
  \input{tables/mean.tex}
  \caption{Comparison of various dimensionality reduction methods without a temporal component (above the dotted line) and approaches to dimensionality reduction with a temporal component (below the dotted line). We note that our method strongly outperforms all dimensionality reduction methods without a time component on time $R^2$, while performing much closer to them on some measures of embedding quality than the other methods with time components. Time $R^2$ is the mean over the seven datasets; the other columns are means of each method's score relative to UMAP's on the same dataset. Bold marks the best value within each block.}
  \label{tab:main-comparison}
\end{table*}

\subsection{Compared Methods}

To evaluate our contribution, we embed these datasets using the following
methods.

\emph{UMAP.}
Ordinary two-dimensional UMAP in version 0.6.0 of its reference
implementation, with 20 nearest neighbors, a minimum distance of 0.1,
Euclidean distances and 500 epochs. All other settings are the defaults of
the library, which means its classic layout pipeline with a spectral
initialization, whereas our method builds on the library's new layout
pipeline.

\emph{1D UMAP + time.}
A one-dimensional UMAP embedding with the same settings, plotted on the
$y$-axis against the time rank of each observation on the $x$-axis.
In the figures, observations that share a time stamp are spread at random
over the share of the axis that their time stamp holds; the scores are
computed without this spreading. The same holds for 1D Aligned UMAP + time.

\emph{1D Aligned UMAP + time.}
Following UMAP's documentation, we cut each dataset into ten overlapping
windows with equal numbers of observations, each of which shares 62.5\% of
its observations with the next. Aligned
UMAP~\cite{aligned_umap_docs,dadu2023aligned} embeds them jointly in one
dimension, and links consecutive windows through the observations which they
share. To plot, each observation takes its position from the one window in
which it is most central, and the resulting one-dimensional embedding is
again plotted against the time rank. We use the same number of neighbors and
minimum distance as above and the library's defaults otherwise (200 epochs
and an alignment regularization of 0.01). For the MNIST dataset, the windows
are the 12 checkpoints and the links join observations of the same image.

\emph{IRIS.}
The authors' implementation~\cite{iris2026} in version 1.0 with its default
settings: 32 nearest neighbors and one million optimization steps per 100
observations. Time is mapped to the radius as in the paper, with the exponent
of the mapping chosen automatically by the implementation. Following the authors' recommendations
for datasets with few distinct time stamps, we switch on the
authors' option that spreads each time stamp over the interval up to the
next when embedding the MNIST and mouse datasets.

\emph{openTSNE and PHATE.}
Two further methods without a time axis, openTSNE~\cite{policar2024opentsne} in
version 1.0.4 and PHATE~\cite{moon2019phate} in version 2.0.0, both with the
defaults of their libraries.

\subsection{Evaluation Metrics}
\label{sec:evaluation-metrics}

We evaluate all methods on how well they capture the actual time structure of
the dataset, the global geometry of the high-dimensional dataset, and how
well they reconstruct its local structure.
Time structure is captured through \emph{time $R^2$}, the cross-validated
$R^2$ of a support vector regression with a quadratic kernel that predicts
the time of an observation from its position in the layout, as in the
evaluation of IRIS~\cite{iris2026}.
Global geometry is captured through the \emph{Spearman $\rho$} between
feature distances in high-dimensional space and layout distances on 200,000
randomly selected pairs of points.
Local structure is captured through the \emph{recall} of $k = 15$ nearest
neighbors, that is, how many of the neighbors in high-dimensional space are
neighbors in the two-dimensional layout. We also evaluate a \emph{temporal}
version of this, in which feature neighbors are the nearest neighbors in
high-dimensional space restricted to time points within 0.1 in rank.
In addition, we report \emph{trustworthiness}~\cite{venna2001} at $k = 15$,
which penalizes neighbors in the layout that are not neighbors in
high-dimensional space, the more so the farther apart they are there.
Finally, we report \emph{class accuracy}, which is, if the dataset comes with
an associated label, how well that label is recaptured from the layout: the
cross-validated accuracy of a classifier that assigns each observation the
most common label among its $k = 15$ nearest neighbors in the layout. Like
\emph{time $R^2$}, it is adapted from the evaluation of IRIS~\cite{iris2026}.

\subsection{Implementation}

All methods were run with a random seed of 42, except IRIS, which does not
expose a random seed. Experiments were run on a MacBook Pro (Apple M3 Max,
16 cores, 128~GB), with Python 3.12 (IRIS: Python 3.11) and Numba 0.68 with 16 threads. To
evaluate the runtime, we take the median of three runs.

%% file: tables/mean.tex
% Best value in bold within each block of methods (without and with a time axis); ties at the displayed precision share it.
% Generated by pipeline.tables from the saved scores.
\begin{tabular}{lrrrrrr}
\toprule
 &  & \multicolumn{5}{c}{Share of UMAP's score on the same dataset} \\
\cmidrule(l){3-7}
Method & \shortstack{Time\\$R^2\;\uparrow$} & \shortstack{NN recall\\$R_{15}\;\uparrow$} & \shortstack{Trustworthiness\\$T_{15}\;\uparrow$} & \shortstack{Temporal NN recall\\$R^{\tau}_{15}\;\uparrow$} & \shortstack{Global\\$\rho_D\;\uparrow$} & \shortstack{Class\\accuracy $\uparrow$} \\
\midrule
UMAP & 0.18 & 1.00 & 1.00 & 1.00 & \textbf{1.00} & 1.00 \\
openTSNE & \textbf{0.24} & \textbf{2.13} & \textbf{1.03} & \textbf{2.06} & 0.92 & \textbf{1.07} \\
PHATE & 0.19 & 0.58 & 0.92 & 0.61 & 0.95 & 0.88 \\
\blockdots{7}
1D UMAP + time & \textbf{0.81} & 0.33 & 0.94 & 0.64 & 0.69 & 0.95 \\
1D Aligned UMAP + time & \textbf{0.81} & 0.35 & 0.93 & 0.64 & 0.71 & 0.94 \\
IRIS & 0.80 & 0.38 & 0.96 & 0.84 & 0.25 & \textbf{0.98} \\
Ours & 0.71 & \textbf{0.79} & \textbf{0.97} & \textbf{1.08} & \textbf{0.83} & \textbf{0.98} \\
\bottomrule
\end{tabular}

%% file: sections/results.tex
\section{Results}
\label{sec:results}

We visualize the functionality of the method in Figure~\ref{fig:wikiart-showcase}, showing six centuries of painting in the WikiArt corpus.
We can easily see that the method orders art movements that follow one another, like Renaissance, Baroque, and Neoclassicism, largely correctly, with transitional periods, while we also see that stylistic groups are pulled together, with the emergence of contemporary, largely abstract painting at the far right of the graphic.
Of course, the structure of this graphic depends as much on the underlying embedding model as on our layout procedure.

Comparisons of the results of UMAP, 1D UMAP + time, 1D Aligned UMAP + time, IRIS, and our method on four example datasets are shown in Figure~\ref{fig:method-comparison}.
Each of our four example datasets (the Alzheimer's literature, \emph{C. elegans} embryogenesis, MNIST classifier training, and mouse prenatal development) is laid out according to these methods and presented side by side.
We see that our method is able to capture the structure found by the original UMAP well, but presents it in a way that makes its temporal evolution, for example the increasing separation between classes in MNIST classifier training or the shift in topics in the Alzheimer's literature, easily recognizable.
We also note that IRIS has a certain tendency to split clusters across time into different sections of the plot, for example the CNS neurons in Figure~\ref{fig:method-comparison}d (mouse prenatal development), from which our proposed method does not suffer.
A version colored by time is attached as Figure~\ref{fig:comparison-time} in the appendix.

\begin{figure*}[t]
  \centering
  \includegraphics[width=\textwidth]{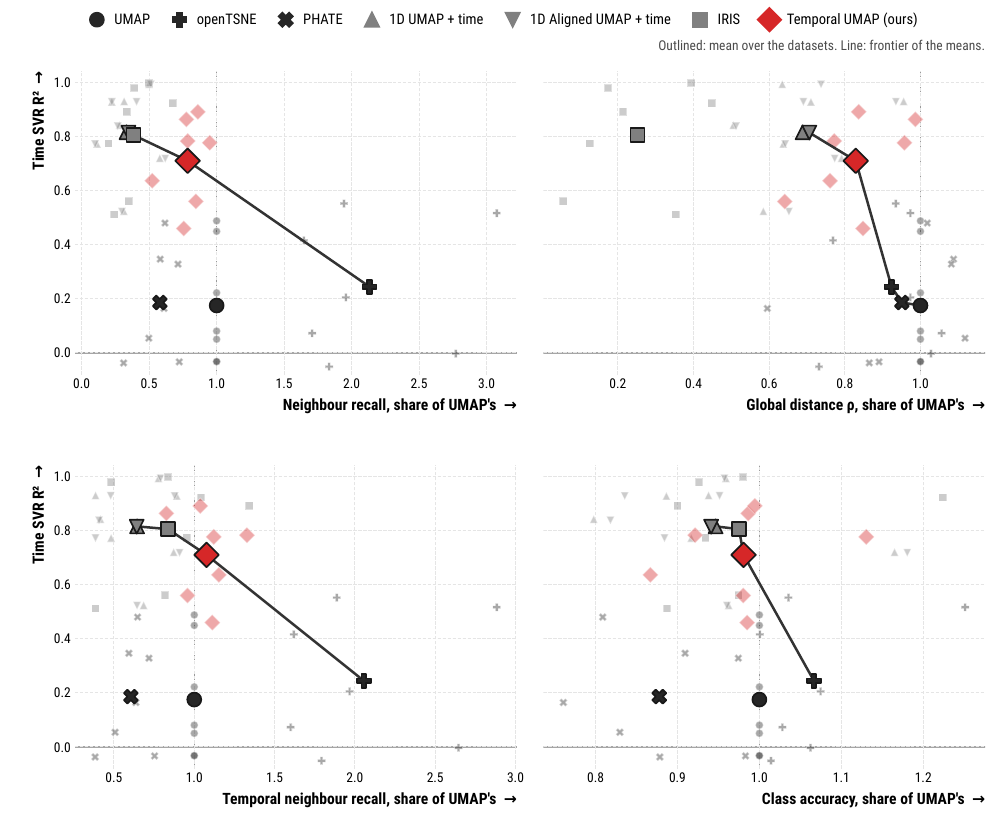}
  \caption{Pareto frontier of the time accuracy versus measures of embedding quality. We show that our method lies at the frontier of the mean scores on all measures.}
  \label{fig:tradeoff-summary}
\end{figure*}

The main results of the comparisons are reported in Table~\ref{tab:main-comparison}.
We find that on time $R^2$, our method slightly underperforms the 1D UMAP + time versions and IRIS, which get the correct arrangement basically by construction.
But at 0.71 it is quite close to their 0.80 to 0.81, sitting much above any of the out-of-the-box methods without the time component, which are led by t-SNE (openTSNE) at 0.24.
On the measures of embedding quality (recall, trustworthiness, class accuracy), it leads or ties all methods with an explicit time component, strongly so on recall, and is often, for example on trustworthiness, global structure recovery ($\rho$), and class accuracy, quite close to the leading non-temporal methods.
The full results are shown in Table~\ref{tab:all-scores} in the appendix.

All in all, this goes to show that our proposed method finds a good trade-off between capturing the temporal ordering of our datasets, making time much more visible than out-of-the-box methods, while still retaining a lot of the performance of out-of-the-box UMAP.
We visualize the frontier of this trade-off of time $R^2$ against local and global measures of recaptured structure in Figure~\ref{fig:tradeoff-summary} and find that, on average over the datasets, our method lies on the Pareto frontier of this trade-off for each of the measures shown.

This \emph{is} a trade-off, and we do sacrifice some temporal exactness to allow for the flexibility of capturing the high-dimensional structure.
Not all data points end up exactly at their correct points in time, and sometimes preserving the clustering structure sacrifices accuracy in temporal placement.
For example, Hokusai's 1831 \emph{The Great Wave} is pulled about fifty years earlier on the graphic than it ought to be.
This can be combated by changing the $\lambda$ parameter and enforcing a stronger loss for exact temporal placement.
A sweep demonstrating the influence of that parameter is shown in Figure~\ref{fig:lambda-sweep} in the appendix.

We find that our proposed alterations add only a small cost to the overall runtime of the algorithm when compared to stock UMAP with its new parallel layout pipeline and that pipeline's default initialization, as the time term adds one inexpensive operation per observation to each epoch of the layout, and the only other extra work is the spectral coordinate computed for the starting layout.
This corresponds to a runtime increase of 5 to 17\% on six of our seven datasets and of 66\% on MNIST classifier training, where the spectral coordinate is slow to compute.
We compare the runtimes on all of our datasets in Figure~\ref{fig:timing} in the appendix.

%% file: sections/discussion.tex
\section{Discussion and Limitations}
\label{sec:discussion}

The main limitation of the proposed method is the trade-off between temporal placement and correct representation of high-dimensional structure, where we sacrifice a little bit of temporal accuracy for large gains in structural representation.
While we think the method usually yields the correct picture of a dataset, it is not possible to date individual data points exactly from their placement.
We strongly advise using the method together with other graphic features, for example adaptive guides as in this work, that make clear where different data points belong.
As the proposed method is based on time ranks, time cannot be directly read off the plot without additional annotations.

We should further note that, similarly to the debates on the reliability of UMAP and t-SNE embeddings~\cite{chari2023specious,lause2024elephant}, a lot of the formal comparisons are very much dependent on the fit of method and evaluation metric.
The time $R^2$ term, for example, is well equipped to handle the temporal arrangement of IRIS around a circle, but much less well equipped to handle the ranked order of our proposed method.
On the other hand, the global $\rho$ measure we use is much more fit for the Euclidean representations of our method and regular UMAP as compared to the radial arrangement of IRIS.
We thus think that while all these measures can be an indication of the performance of either of these methods, they should not be the only guide to method choice. The particular setting and the details of the target application are crucial for choosing the correct method.

Finally, the method is in no way constrained to actual time and can be applied to any ordinal variable.
To demonstrate this, in Figure~\ref{fig:reddit-partisan} in the appendix, we show a visualization of the political spectrum of Reddit using data from Waller and Anderson~\cite{waller2021social,waller_social_data}, using partisan scores that they derive from embeddings of Reddit communities as an alternative axis for layout.
We think a lot of new and interesting visualizations are possible based on the introduction of custom losses alongside dimensionality reduction methods.

%% file: sections/conclusion.tex
\section{Conclusion}
\label{sec:conclusion}

We have introduced a novel method for visualizing high-dimensional data with a temporal component and shown that, when judged on our demands for a technique that makes temporal structure visible in such data, it compares favorably both to out-of-the-box methods of dimensionality reduction and to the currently available options for visualizing such data.

%% file: sections/ai_usage.tex
AI assistants (Claude Fable 5.2 and GPT-Astra 6.1) were used in the preparation of this paper: to suggest code during exploration and final implementation, to produce the figures, to fill in mechanistic details under the author's direction, and for proofreading and editing.

%% file: sections/appendix.tex
\section{Additional Figures and Tables}
\label{sec:additional-figures}

\begin{center}
  \includegraphics[width=\textwidth,height=.8\textheight,keepaspectratio]{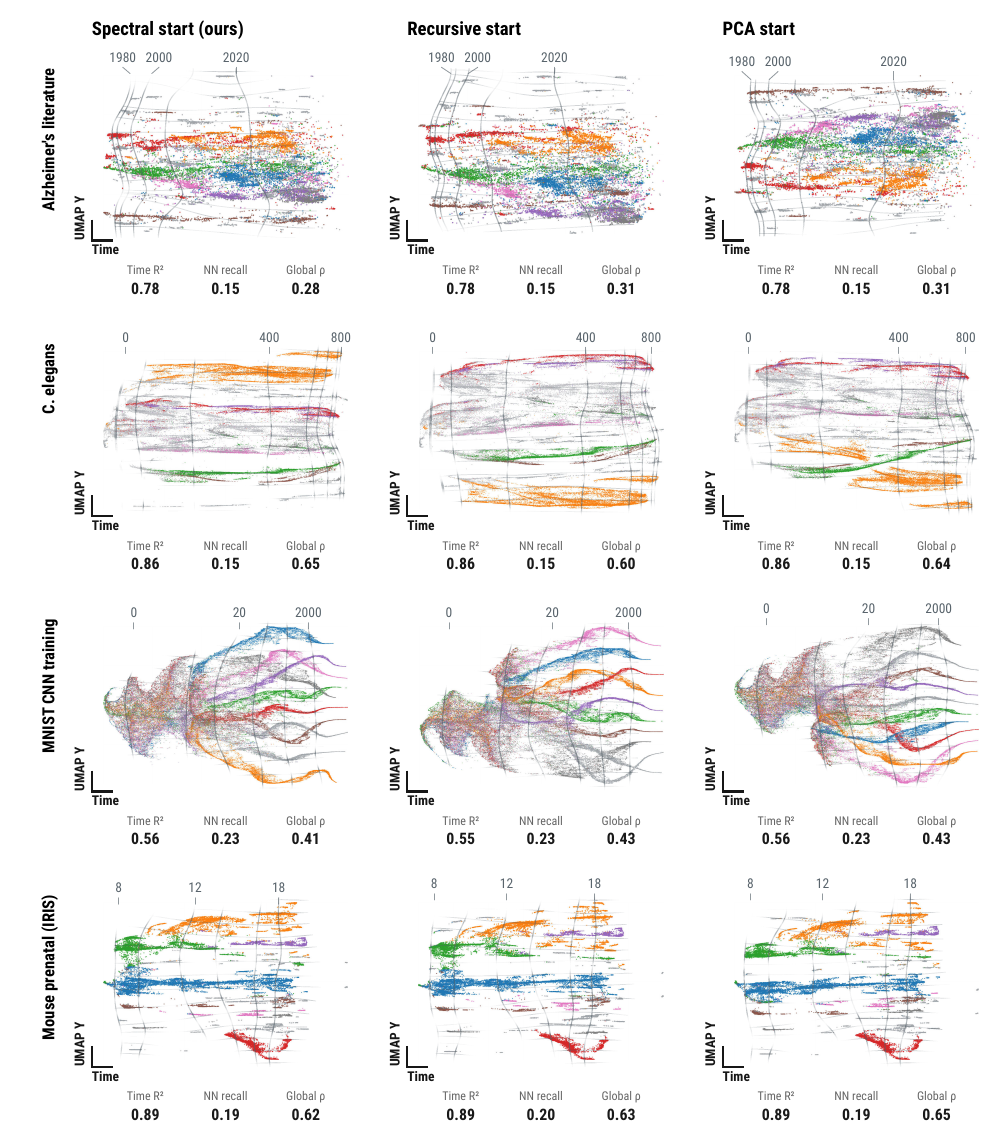}
  \captionof{figure}{Comparison of final maps built on a spectral, a recursive, and a PCA start. The proposed implementation recommends the usage of a spectral layout due to its perceived qualitative superiority, but other initializations are available and will yield good results as well.}
  \label{fig:start-final-maps}
\end{center}

\begin{figure*}[p]
  \centering
  \includegraphics[width=\textwidth,height=.88\textheight,keepaspectratio]{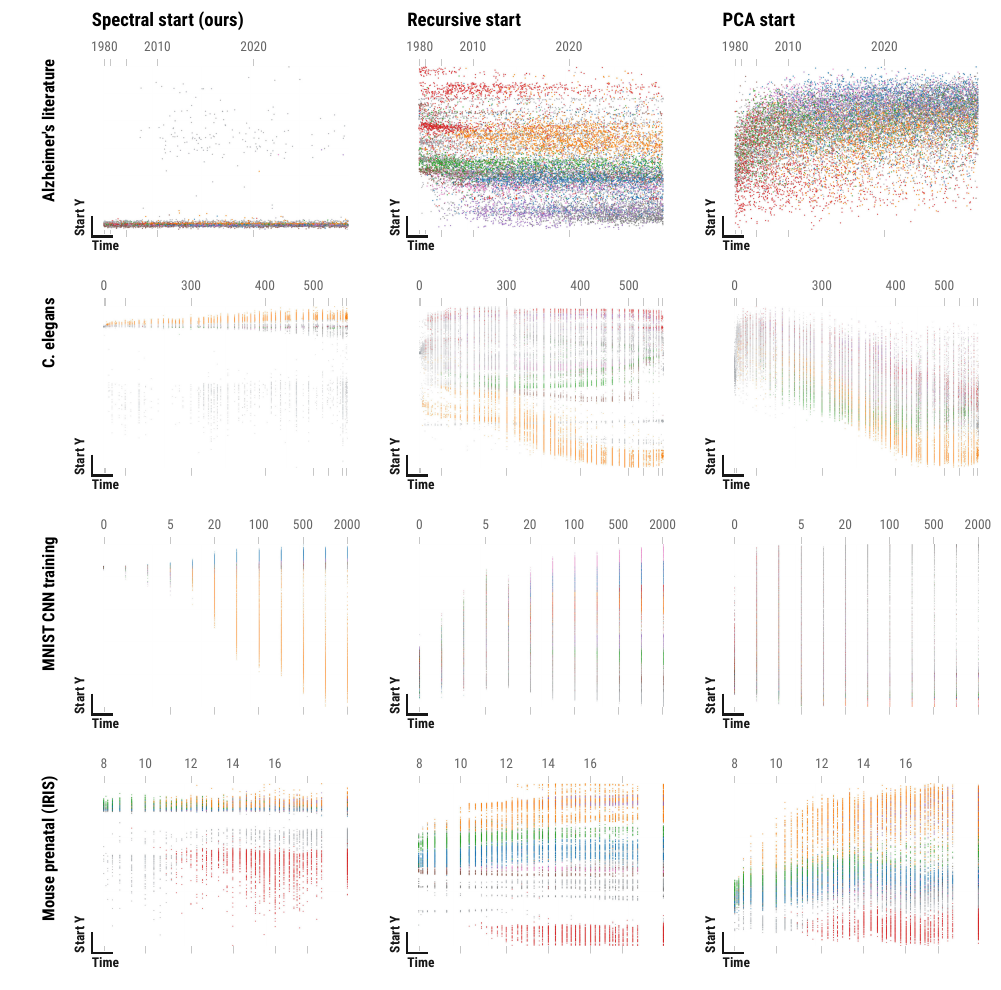}
  \caption{Initialization layouts for a spectral, recursive, and PCA start. The proposed implementation recommends the usage of a spectral layout due to its perceived qualitative superiority, but other initializations are available and will yield good results as well.}
  \label{fig:start-layouts}
\end{figure*}

\begin{figure*}[t]
  \centering
  \includegraphics[width=\textwidth,height=.8\textheight,keepaspectratio]{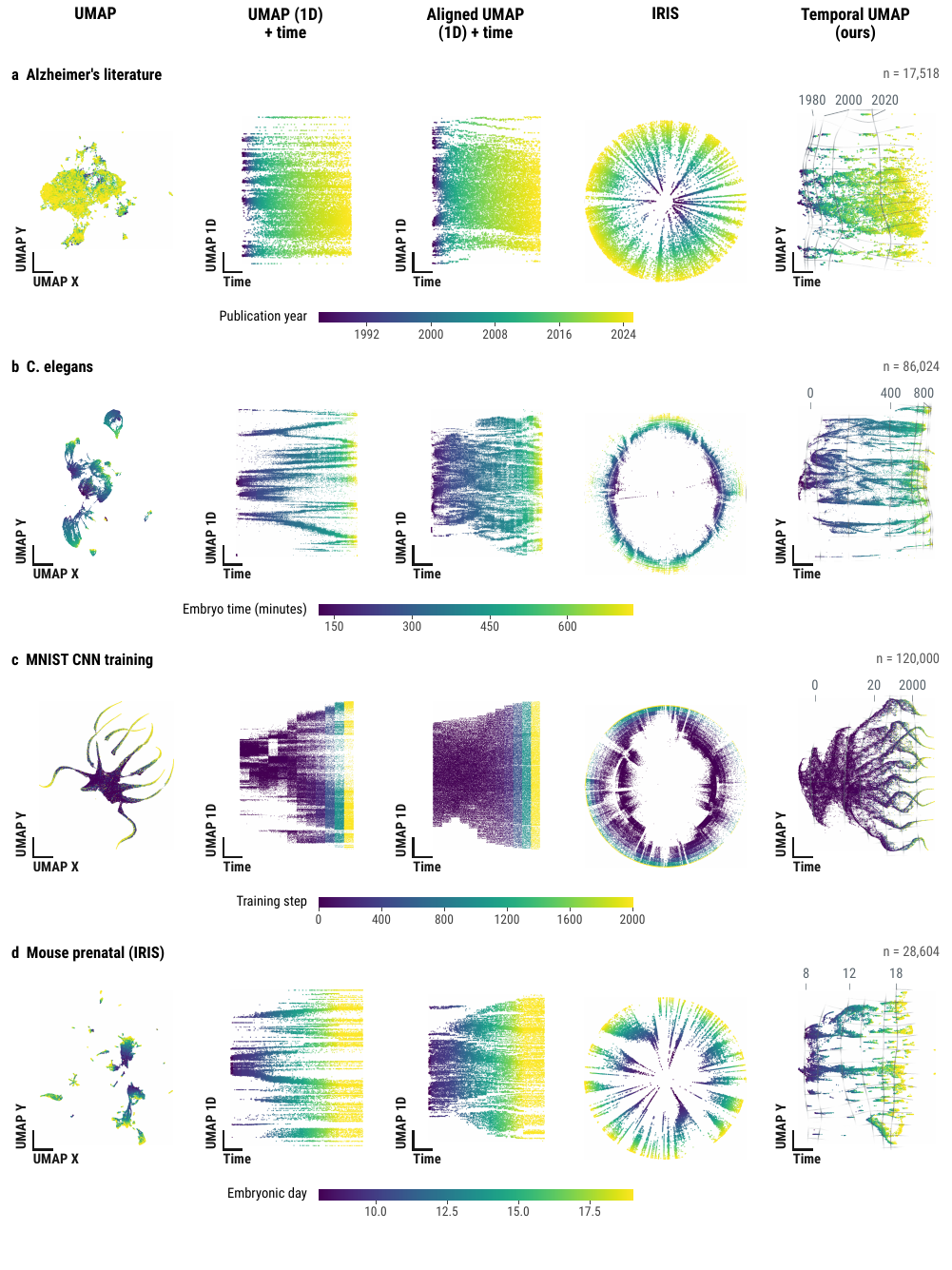}
  \caption{Comparisons reported in Figure~\ref{fig:method-comparison}, colored by the time variable. Tied time stamps are spread out for display, as in Figure~\ref{fig:method-comparison}.}
  \label{fig:comparison-time}
\end{figure*}

\begin{table*}[p]
  \centering\footnotesize\setlength{\tabcolsep}{4pt}\renewcommand{\arraystretch}{.92}
  \input{tables/all.tex}
  \caption{Exact values of all compared methods under all measures for all datasets under consideration. Averages, relative to UMAP for all measures but time $R^2$, are reported in Table~\ref{tab:main-comparison}.}
  \label{tab:all-scores}
\end{table*}

\begin{figure*}[p]
  \centering
  \includegraphics[width=\textwidth,height=.85\textheight,keepaspectratio]{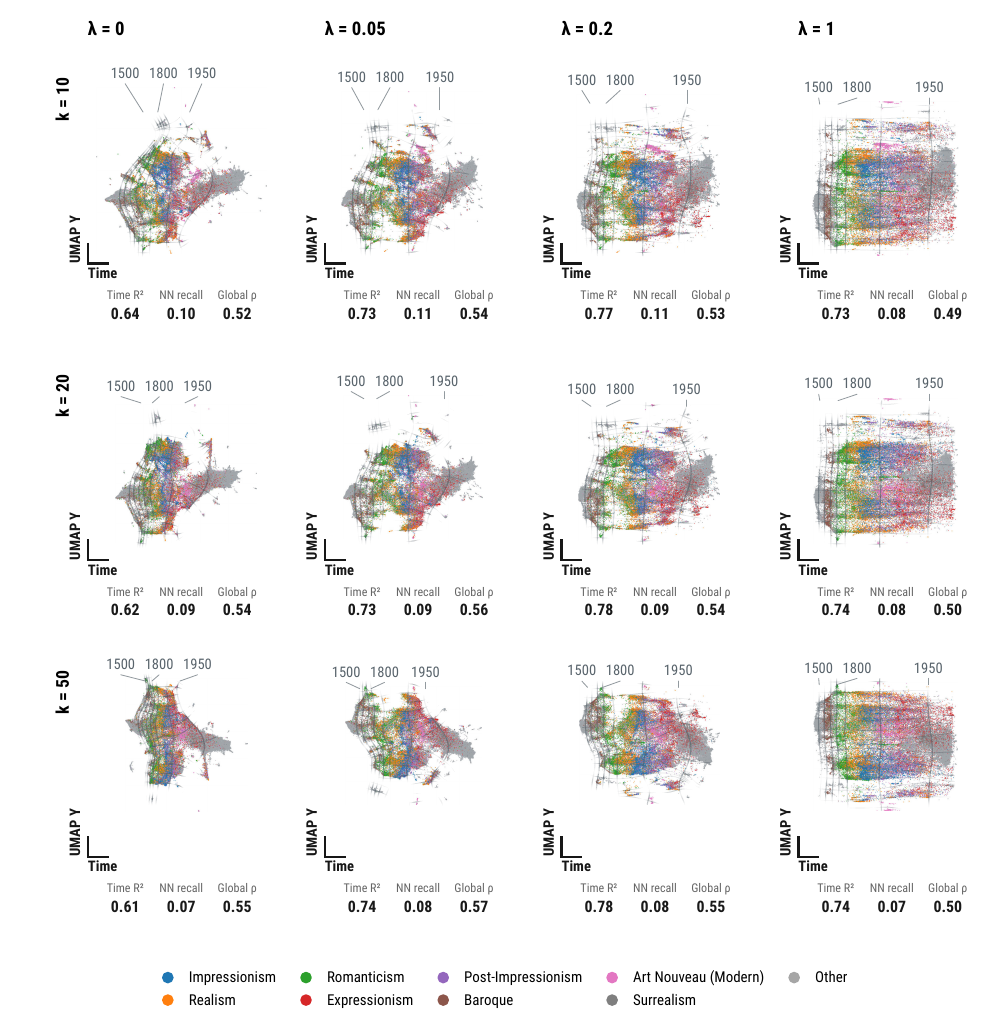}
  \caption{Visualization of the influence of the $\lambda$ and the $k$-nearest neighbors hyperparameters on the method. We note that a lower $\lambda$ achieves worse temporal alignment, while a very high $\lambda$ tends to stretch out the embedding and mush clusters together. A lower $k$-nearest neighbors value leads to more distinct small-scale clusters, while a higher value leads to better global organization, as can be seen in the higher correlation of high-dimensional and low-dimensional distances $\rho$.}
  \label{fig:lambda-sweep}
\end{figure*}

\begin{figure*}[t]
  \centering
  \includegraphics[width=\textwidth]{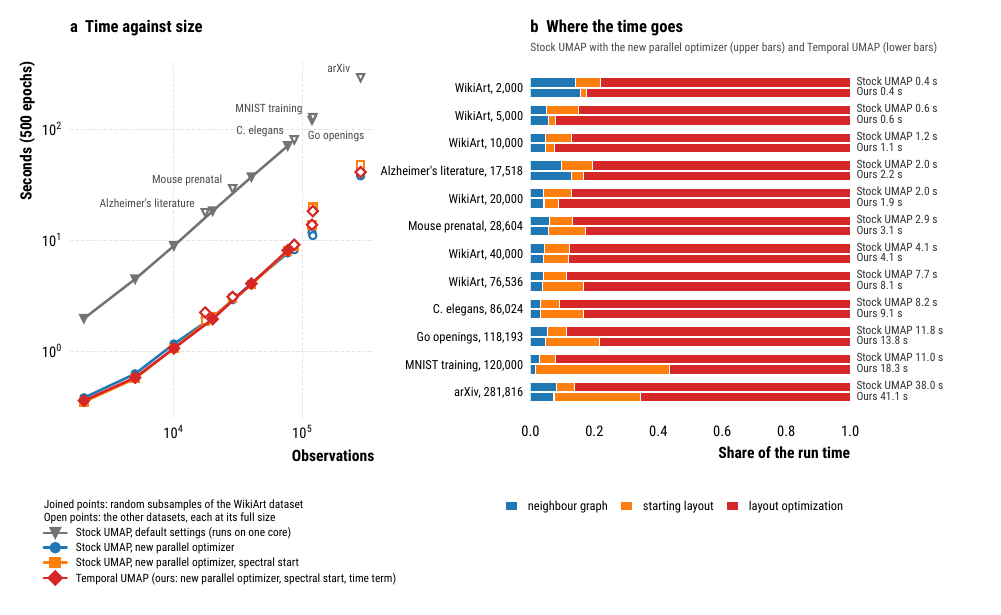}
  \caption{a) Comparison of the runtimes in seconds for our variation of UMAP and for current stock UMAP with default settings, with a parallel optimizer, and with a parallel optimizer and a spectral start. Small samples are measured by subsampling WikiArt; these data points are joined by lines. b) Time spent on different parts of the algorithm. We note that most of the runtime difference comes from unlucky spectral embeddings in specific datasets and that the additional loss changes the layout optimization time only marginally.}
  \label{fig:timing}
\end{figure*}

\begin{figure*}[t]
  \centering
  \includegraphics[width=\textwidth]{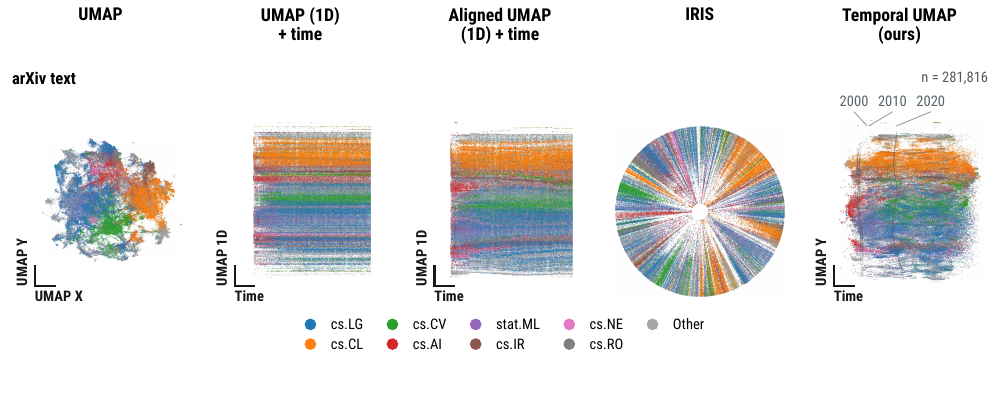}
  \caption{Comparison of the arXiv dataset across several methods under consideration. Tied time stamps are spread out for display, as in Figure~\ref{fig:method-comparison}.}
  \label{fig:comparison-arxiv}
\end{figure*}

\begin{figure*}[t]
  \centering
  \includegraphics[width=\textwidth]{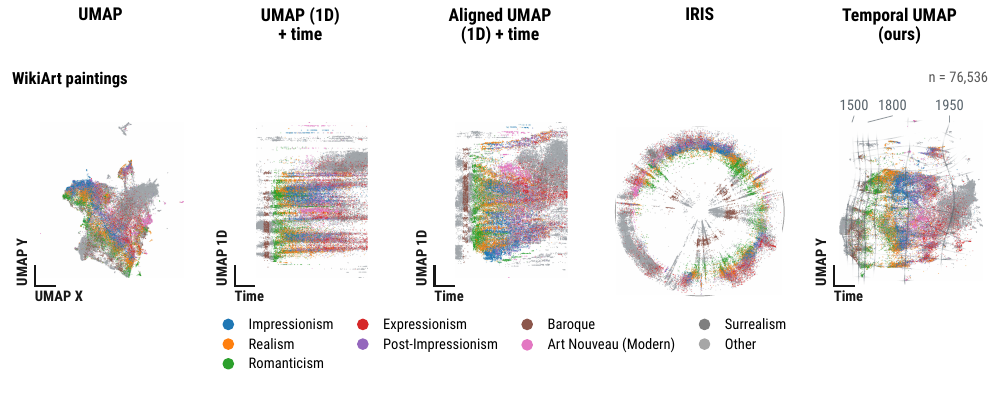}
  \caption{Comparison of the WikiArt dataset across several methods under consideration. Tied time stamps are spread out for display, as in Figure~\ref{fig:method-comparison}.}
  \label{fig:comparison-wikiart}
\end{figure*}

\begin{figure*}[t]
  \centering
  \includegraphics[width=\textwidth]{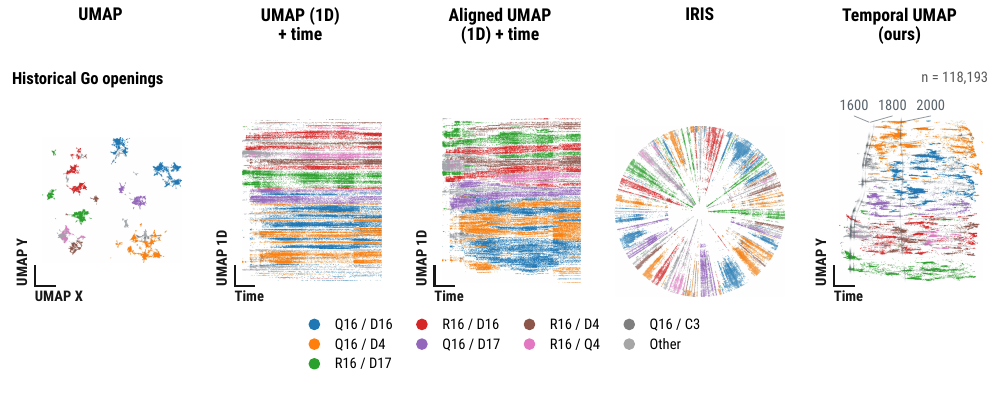}
  \caption{Comparison of the Go openings dataset across several methods under consideration. Tied time stamps are spread out for display, as in Figure~\ref{fig:method-comparison}.}
  \label{fig:comparison-go}
\end{figure*}

\begin{figure*}[t]
  \centering
  \includegraphics[width=\textwidth,height=.8\textheight,keepaspectratio]{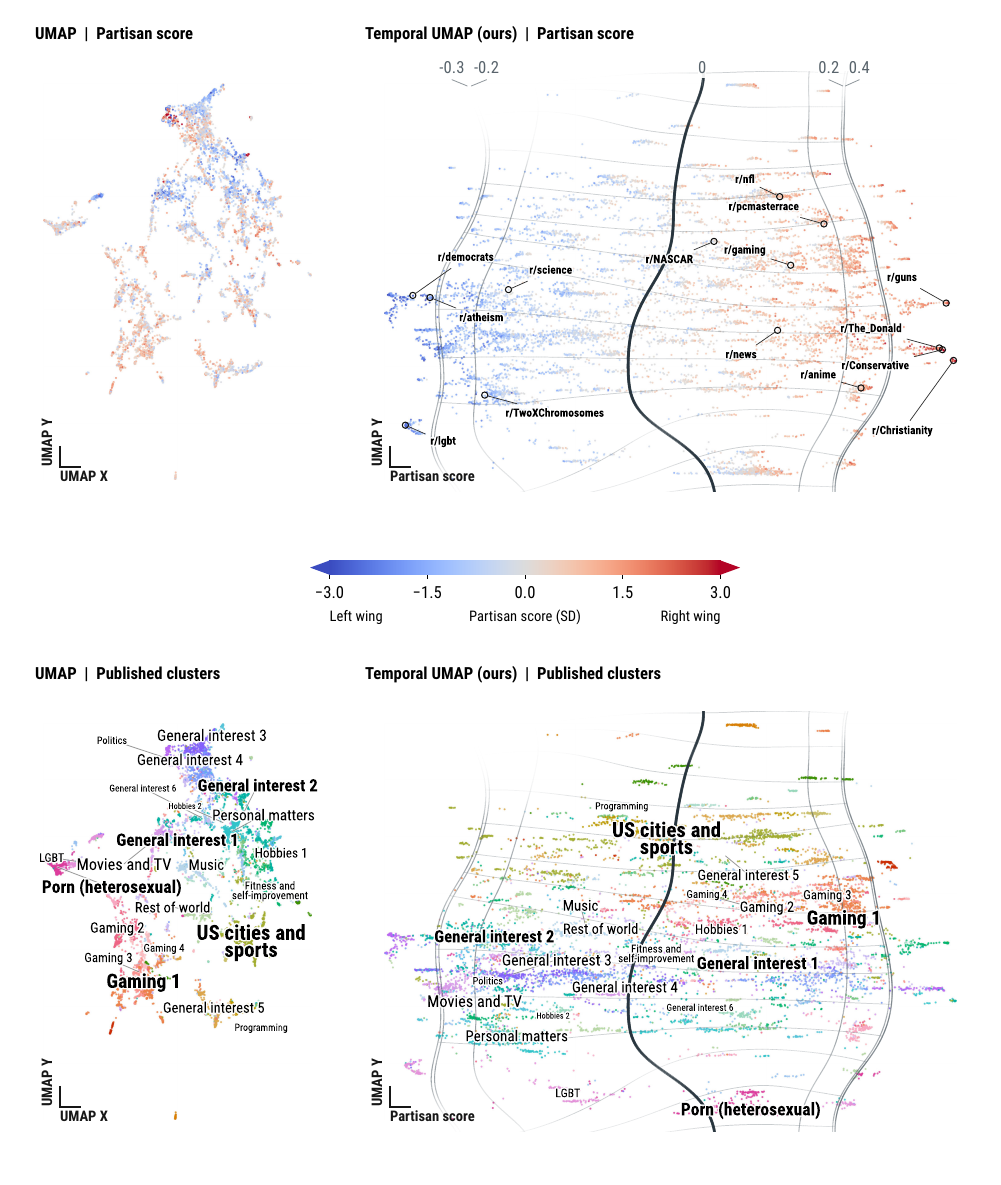}
  \caption{Visualization of embeddings of subreddits drawn from~\cite{waller2021social}, using partisan scores instead of time as the additional axis. We can see how some subreddits, for example various clusters of gaming subreddits, are pushed further to the right, while others are pushed much further to the left.}
  \label{fig:reddit-partisan}
\end{figure*}

%% file: tables/all.tex
% Best value in bold within each block of methods (without and with a time axis); ties at the displayed precision share it.
% Generated by pipeline.tables from the saved scores.
\begin{tabular}{lrrrrrr}
\toprule
Method & \shortstack{Time\\$R^2\;\uparrow$} & \shortstack{NN recall\\$R_{15}\;\uparrow$} & \shortstack{Trustworthiness\\$T_{15}\;\uparrow$} & \shortstack{Temporal NN recall\\$R^{\tau}_{15}\;\uparrow$} & \shortstack{Global\\$\rho_D\;\uparrow$} & \shortstack{Class\\accuracy $\uparrow$} \\
\midrule
\multicolumn{7}{l}{\textit{Alzheimer's literature (17,518 observations)}} \\
UMAP & 0.050 & 0.188 & 0.915 & 0.109 & 0.365 & 0.815 \\
openTSNE & \textbf{0.073} & \textbf{0.321} & \textbf{0.956} & \textbf{0.174} & 0.386 & \textbf{0.838} \\
PHATE & 0.054 & 0.094 & 0.812 & 0.055 & \textbf{0.408} & 0.676 \\
\blockdots{7}
1D UMAP + time & \textbf{0.927} & 0.042 & 0.830 & 0.097 & 0.259 & 0.723 \\
1D Aligned UMAP + time & \textbf{0.927} & 0.042 & 0.805 & 0.096 & 0.252 & 0.681 \\
IRIS & 0.891 & 0.063 & 0.867 & \textbf{0.146} & 0.078 & 0.734 \\
Ours & 0.782 & \textbf{0.148} & \textbf{0.870} & 0.145 & \textbf{0.282} & \textbf{0.751} \\
\midrule
\multicolumn{7}{l}{\textit{\emph{C. elegans} embryogenesis (86,024 observations)}} \\
UMAP & 0.081 & 0.191 & 0.990 & 0.182 & 0.663 & 0.875 \\
openTSNE & \textbf{0.552} & \textbf{0.372} & \textbf{0.998} & \textbf{0.343} & 0.620 & \textbf{0.906} \\
PHATE & 0.346 & 0.111 & 0.933 & 0.108 & \textbf{0.722} & 0.796 \\
\blockdots{7}
1D UMAP + time & 0.929 & 0.060 & 0.973 & 0.070 & 0.634 & 0.821 \\
1D Aligned UMAP + time & 0.928 & 0.078 & 0.969 & 0.087 & 0.620 & 0.833 \\
IRIS & \textbf{0.979} & 0.074 & 0.954 & 0.088 & 0.115 & 0.811 \\
Ours & 0.863 & \textbf{0.149} & \textbf{0.985} & \textbf{0.150} & \textbf{0.655} & \textbf{0.863} \\
\midrule
\multicolumn{7}{l}{\textit{MNIST classifier training (120,000 observations)}} \\
UMAP & \textbf{0.449} & 0.277 & 0.991 & 0.225 & \textbf{0.637} & 0.643 \\
openTSNE & 0.205 & \textbf{0.543} & \textbf{1.000} & \textbf{0.443} & 0.620 & \textbf{0.691} \\
PHATE & 0.164 & 0.169 & 0.839 & 0.144 & 0.379 & 0.489 \\
\blockdots{7}
1D UMAP + time & \textbf{0.841} & 0.078 & 0.852 & 0.094 & 0.321 & 0.513 \\
1D Aligned UMAP + time & 0.838 & 0.074 & 0.861 & 0.092 & 0.326 & 0.526 \\
IRIS & 0.511 & 0.067 & 0.895 & 0.087 & 0.225 & 0.570 \\
Ours & 0.560 & \textbf{0.235} & \textbf{0.965} & \textbf{0.216} & \textbf{0.408} & \textbf{0.630} \\
\midrule
\multicolumn{7}{l}{\textit{Mouse prenatal development (28,604 observations)}} \\
UMAP & 0.222 & 0.225 & 0.979 & 0.196 & 0.740 & \textbf{0.975} \\
openTSNE & \textbf{0.416} & \textbf{0.370} & \textbf{0.991} & \textbf{0.317} & 0.569 & \textbf{0.975} \\
PHATE & 0.328 & 0.160 & 0.952 & 0.140 & \textbf{0.800} & 0.950 \\
\blockdots{7}
1D UMAP + time & 0.993 & 0.112 & 0.950 & 0.152 & 0.469 & 0.935 \\
1D Aligned UMAP + time & 0.992 & 0.115 & 0.951 & 0.154 & 0.545 & 0.933 \\
IRIS & \textbf{0.997} & 0.112 & 0.969 & 0.163 & 0.292 & 0.955 \\
Ours & 0.891 & \textbf{0.194} & \textbf{0.974} & \textbf{0.203} & \textbf{0.619} & \textbf{0.969} \\
\midrule
\multicolumn{7}{l}{\textit{arXiv (281,816 observations)}} \\
UMAP & $-$0.033 & 0.097 & 0.932 & 0.051 & 0.378 & 0.586 \\
openTSNE & \textbf{$-$0.003} & \textbf{0.268} & \textbf{0.988} & \textbf{0.135} & \textbf{0.388} & \textbf{0.623} \\
PHATE & $-$0.037 & 0.030 & 0.808 & 0.020 & 0.326 & 0.515 \\
\blockdots{7}
1D UMAP + time & 0.772 & 0.011 & 0.834 & 0.025 & 0.241 & 0.537 \\
1D Aligned UMAP + time & 0.772 & 0.010 & 0.789 & 0.020 & 0.243 & 0.518 \\
IRIS & \textbf{0.774} & 0.019 & \textbf{0.896} & 0.049 & 0.048 & \textbf{0.548} \\
Ours & 0.636 & \textbf{0.051} & 0.814 & \textbf{0.059} & \textbf{0.287} & 0.508 \\
\midrule
\multicolumn{7}{l}{\textit{WikiArt (76,536 observations)}} \\
UMAP & 0.488 & 0.099 & 0.945 & 0.087 & 0.566 & 0.404 \\
openTSNE & \textbf{0.516} & \textbf{0.304} & \textbf{0.990} & \textbf{0.251} & 0.551 & \textbf{0.505} \\
PHATE & 0.480 & 0.061 & 0.883 & 0.056 & \textbf{0.576} & 0.327 \\
\blockdots{7}
1D UMAP + time & 0.720 & 0.057 & 0.925 & 0.076 & 0.448 & 0.470 \\
1D Aligned UMAP + time & 0.718 & 0.061 & 0.916 & 0.079 & 0.438 & 0.477 \\
IRIS & \textbf{0.922} & 0.067 & \textbf{0.943} & 0.091 & 0.253 & \textbf{0.494} \\
Ours & 0.776 & \textbf{0.094} & 0.928 & \textbf{0.097} & \textbf{0.542} & 0.456 \\
\midrule
\multicolumn{7}{l}{\textit{Go openings (118,193 observations)}} \\
UMAP & \textbf{$-$0.032} & 0.190 & 0.990 & 0.143 & \textbf{0.684} & 0.927 \\
openTSNE & $-$0.051 & \textbf{0.348} & \textbf{0.996} & \textbf{0.256} & 0.500 & \textbf{0.941} \\
PHATE & $-$0.033 & 0.137 & 0.972 & 0.107 & 0.609 & 0.912 \\
\blockdots{7}
1D UMAP + time & 0.523 & 0.059 & 0.963 & 0.098 & 0.400 & 0.893 \\
1D Aligned UMAP + time & 0.522 & 0.057 & 0.957 & 0.092 & 0.446 & 0.891 \\
IRIS & \textbf{0.560} & 0.066 & 0.972 & 0.117 & 0.038 & 0.904 \\
Ours & 0.460 & \textbf{0.144} & \textbf{0.981} & \textbf{0.159} & \textbf{0.580} & \textbf{0.914} \\
\bottomrule
\end{tabular}

%% file: main.bbl
\begin{thebibliography}{10}

\bibitem{anders2018tsne}
F.~Anders, C.~Chiappini, B.~X. Santiago, G.~Matijevi{\v c}, A.~B. Queiroz,
  M.~Steinmetz, and G.~Guiglion.
\newblock Dissecting stellar chemical abundance space with {t-SNE}.
\newblock {\em Astronomy \& Astrophysics}, 619:A125, 2018.

\bibitem{wikiart_dataset}
{Artificio}.
\newblock {WikiArt}.
\newblock Hugging Face dataset,
  \url{https://huggingface.co/datasets/Artificio/WikiArt}.
\newblock Revision b9190341f1939b12ce99c0b3120590e9d24033dc of 18 January 2023.

\bibitem{becht2019umap}
Etienne Becht, Leland McInnes, John Healy, Charles-Antoine Dutertre, Immanuel
  W.~H. Kwok, Lai~Guan Ng, Florent Ginhoux, and Evan~W. Newell.
\newblock Dimensionality reduction for visualizing single-cell data using
  {UMAP}.
\newblock {\em Nature Biotechnology}, 37(1):38--44, 2019.

\bibitem{beheim2025go}
Bret Beheim.
\newblock Opening strategies in the game of {Go} from feudalism to superhuman
  {AI}.
\newblock {\em Evolutionary Human Sciences}, 7:e28, 2025.

\bibitem{boehm2022theoretical}
Alexander B{\"o}hm, Stefan Reiners-Selbach, Jan Baedke, Alejandro
  F{\'a}bregas~Tejeda, and Daniel~J. Nicholson.
\newblock What was theoretical biology? {A} topic-modelling analysis of a
  multilingual corpus of monographs and journals, 1914--1945.
\newblock In Michaela Geierhos, editor, {\em {DHd2022}: Kulturen des digitalen
  Ged{\"a}chtnisses. Konferenzabstracts}. Zenodo, 2022.

\bibitem{chari2023specious}
Tara Chari and Lior Pachter.
\newblock The specious art of single-cell genomics.
\newblock {\em PLOS Computational Biology}, 19(8):e1011288, 2023.

\bibitem{coimbra2016explaining}
Danilo~B. Coimbra, Rafael~M. Martins, T{\'a}cito T. A.~T. Neves, Alexandru~C.
  Telea, and Fernando~V. Paulovich.
\newblock Explaining three-dimensional dimensionality reduction plots.
\newblock {\em Information Visualization}, 15(2):154--172, 2016.

\bibitem{dadu2023aligned}
Anant Dadu et~al.
\newblock Application of {Aligned-UMAP} to longitudinal biomedical studies.
\newblock {\em Patterns}, 4(6):100741, 2023.

\bibitem{debodt2025lowdimensional}
Cyril de~Bodt, Alex Diaz-Papkovich, et~al.
\newblock Low-dimensional embeddings of high-dimensional data.
\newblock arXiv:2508.15929, 2025.

\bibitem{diazpapkovich2019umap}
Alex Diaz-Papkovich, Luke Anderson-Trocm{\'e}, Chief Ben-Eghan, and Simon
  Gravel.
\newblock {UMAP} reveals cryptic population structure and phenotype
  heterogeneity in large genomic cohorts.
\newblock {\em PLoS Genetics}, 15(11):e1008432, 2019.

\bibitem{gonzalezmarquez2024landscape}
Rita Gonz{\'a}lez-M{\'a}rquez, Luca Schmidt, Benjamin~M. Schmidt, Philipp
  Berens, and Dmitry Kobak.
\newblock The landscape of biomedical research.
\newblock {\em Patterns}, 5(6):100968, 2024.

\bibitem{jackle2016temporal}
Dominik J{\"a}ckle, Fabian Fischer, Tobias Schreck, and Daniel~A. Keim.
\newblock Temporal {MDS} plots for analysis of multivariate data.
\newblock {\em IEEE Transactions on Visualization and Computer Graphics},
  22(1):141--150, 2016.

\bibitem{kingma2015adam}
Diederik~P. Kingma and Jimmy Ba.
\newblock Adam: A method for stochastic optimization.
\newblock In {\em International Conference on Learning Representations (ICLR)},
  2015.

\bibitem{kobak2019art}
Dmitry Kobak and Philipp Berens.
\newblock The art of using {t-SNE} for single-cell transcriptomics.
\newblock {\em Nature Communications}, 10(1):5416, 2019.

\bibitem{lause2024elephant}
Jan Lause, Philipp Berens, and Dmitry Kobak.
\newblock The art of seeing the elephant in the room: {2D} embeddings of
  single-cell data do make sense.
\newblock {\em PLOS Computational Biology}, 20(10):e1012403, 2024.

\bibitem{luhmann2022dh}
Jan Luhmann and Manuel Burghardt.
\newblock Digital humanities---a discipline in its own right? {An} analysis of
  the role and position of digital humanities in the academic landscape.
\newblock {\em Journal of the Association for Information Science and
  Technology}, 73(2):148--171, 2022.

\bibitem{arxiv_ml_dataset}
Leland McInnes.
\newblock {arxiv\_ml}: arxiv titles, abstracts and embeddings.
\newblock \url{https://huggingface.co/datasets/lmcinnes/arxiv_ml}.
\newblock Accessed October 2026. Nomic-embed-text-v2-moe embeddings.

\bibitem{umap_arxiv}
Leland McInnes, John Healy, and James Melville.
\newblock {UMAP}: Uniform manifold approximation and projection for dimension
  reduction.
\newblock {\em arXiv:1802.03426v3}, 2020.

\bibitem{umap_repo}
Leland McInnes, John Healy, Nathaniel Saul, and Lukas Gro{\ss}berger.
\newblock {UMAP}: Uniform manifold approximation and projection.
\newblock {\em Journal of Open Source Software}, 3(29):861, 2018.
\newblock Software, version 0.6.0 (November 2026):
  \url{https://github.com/lmcinnes/umap}.

\bibitem{moon2019phate}
Kevin~R. Moon, David van Dijk, Zheng Wang, Scott Gigante, Daniel~B. Burkhardt,
  William~S. Chen, Kristina Yim, Antonia van~den Elzen, Matthew~J. Hirn,
  Ronald~R. Coifman, Natalia~B. Ivanova, Guy Wolf, and Smita Krishnaswamy.
\newblock Visualizing structure and transitions in high-dimensional biological
  data.
\newblock {\em Nature Biotechnology}, 37(12):1482--1492, 2019.

\bibitem{noichl2021modeling}
Maximilian Noichl.
\newblock Modeling the structure of recent philosophy.
\newblock {\em Synthese}, 198(6):5089--5100, 2021.

\bibitem{noichl2023templates}
Maximilian Noichl.
\newblock How localized are computational templates? {A} machine learning
  approach.
\newblock {\em Synthese}, 201(3):107, 2023.

\bibitem{iris2026}
Brian Ondov, Chia-Hsuan Chang, Weipeng Zhou, Xingjian Zhang, Xueqing Peng,
  Yutong Xie, Huan He, Qiaozhu Mei, and Hua Xu.
\newblock {IRIS}: Time-structured manifold projections.
\newblock \url{https://arxiv.org/abs/2605.30810}, 2026.
\newblock Author implementation: \url{https://github.com/BIDS-Xu-Lab/IRIS}.

\bibitem{iris_mouse_data}
Brian Ondov et~al.
\newblock {IRIS} mouse embryogenesis tutorial and released cell subset.
\newblock \url{https://osf.io/yd9mf/}.
\newblock 28,604 cells; tutorial source commit
  10185871797175921c1c21576ca7b69bfcaaf431 at
  \url{https://github.com/BIDS-Xu-Lab/IRIS}.

\bibitem{packer2019}
Jonathan~S. Packer et~al.
\newblock A lineage-resolved molecular atlas of {C. elegans} embryogenesis at
  single-cell resolution.
\newblock {\em Science}, 365(6459):eaax1971, 2019.

\bibitem{policar2024opentsne}
Pavlin~G. Poli{\v c}ar, Martin Stra{\v z}ar, and Bla{\v z} Zupan.
\newblock {openTSNE}: A modular {Python} library for {t-SNE} dimensionality
  reduction and embedding.
\newblock {\em Journal of Statistical Software}, 109(3):1--30, 2024.

\bibitem{policar2025temporal}
Pavlin~G. Poli{\v c}ar and Bla{\v z} Zupan.
\newblock Uncovering temporal patterns in visualizations of high-dimensional
  data.
\newblock {\em Machine Learning}, 114(2):35, 2025.

\bibitem{prasad2026evolved}
Vidya Prasad, Hans van Gorp, Christina Humer, Ruud J.~G. van Sloun, Anna
  Vilanova, and Nicola Pezzotti.
\newblock {EvolvED}: Evolutionary embeddings to understand the generation
  process of diffusion models.
\newblock {\em Computer Graphics Forum}, 45(1):e70301, 2026.

\bibitem{probst2020tmap}
Daniel Probst and Jean-Louis Reymond.
\newblock Visualization of very large high-dimensional data sets as minimum
  spanning trees.
\newblock {\em Journal of Cheminformatics}, 12(1):12, 2020.

\bibitem{qiu2024mouse}
Chengxiang Qiu, Beth~K. Martin, Ian~C. Welsh, et~al.
\newblock A single-cell time-lapse of mouse prenatal development from gastrula
  to birth.
\newblock {\em Nature}, 626(8001):1084--1093, 2024.

\bibitem{quinn2019inpca}
Katherine~N. Quinn, Colin~B. Clement, Francesco De~Bernardis, Michael~D.
  Niemack, and James~P. Sethna.
\newblock Visualizing probabilistic models and data with intensive principal
  component analysis.
\newblock {\em Proceedings of the National Academy of Sciences},
  116(28):13762--13767, 2019.

\bibitem{rauber2017hidden}
Paulo~E. Rauber, Samuel~G. Fadel, Alexandre~X. Falc{\~a}o, and Alexandru~C.
  Telea.
\newblock Visualizing the hidden activity of artificial neural networks.
\newblock {\em IEEE Transactions on Visualization and Computer Graphics},
  23(1):101--110, 2017.

\bibitem{traven2017galah}
G.~Traven, G.~Matijevi{\v c}, T.~Zwitter, et~al.
\newblock The {GALAH} survey: Classification and diagnostics with {t-SNE}
  reduction of spectral information.
\newblock {\em The Astrophysical Journal Supplement Series}, 228(2):24, 2017.

\bibitem{tschannen2025siglip2}
Michael Tschannen, Alexey Gritsenko, Xiao Wang, Muhammad~Ferjad Naeem, Ibrahim
  Alabdulmohsin, Nikhil Parthasarathy, Talfan Evans, Lucas Beyer, Ye~Xia, Basil
  Mustafa, Olivier H{\'e}naff, Jeremiah Harmsen, Andreas Steiner, and Xiaohua
  Zhai.
\newblock {SigLIP} 2: Multilingual vision-language encoders with improved
  semantic understanding, localization, and dense features.
\newblock arXiv:2502.14786, 2025.

\bibitem{aligned_umap_docs}
{umap-learn developers}.
\newblock How to use {AlignedUMAP}.
\newblock umap-learn documentation,
  \url{https://umap-learn.readthedocs.io/en/latest/aligned_umap_basic_usage.html}.
\newblock Accessed 13 December 2026.

\bibitem{vandermaaten2008tsne}
Laurens van~der Maaten and Geoffrey Hinton.
\newblock Visualizing data using {t-SNE}.
\newblock {\em Journal of Machine Learning Research}, 9(86):2579--2605, 2008.

\bibitem{venna2001}
Jarkko Venna and Samuel Kaski.
\newblock Neighborhood preservation in nonlinear projection methods: An
  experimental study.
\newblock In Georg Dorffner, Horst Bischof, and Kurt Hornik, editors, {\em
  Artificial Neural Networks --- ICANN 2001}, volume 2130 of {\em Lecture Notes
  in Computer Science}, pages 485--491. Springer, 2001.

\bibitem{waller_social_data}
Isaac Waller and Ashton Anderson.
\newblock {Reddit} social dimensions: community embeddings, scores and
  published clusters.
\newblock \url{https://github.com/CSSLab/social-dimensions}.
\newblock Source commit 93a0ac41dfe454e3c71124470a8254ca30cb33a3; accessed
  October 2026.

\bibitem{waller2021social}
Isaac Waller and Ashton Anderson.
\newblock Quantifying social organization and political polarization in online
  platforms.
\newblock {\em Nature}, 600(7888):264--268, 2021.

\bibitem{wevers2020visual}
Melvin Wevers and Thomas Smits.
\newblock The visual digital turn: Using neural networks to study historical
  images.
\newblock {\em Digital Scholarship in the Humanities}, 35(1):194--207, 2020.

\end{thebibliography}
